\documentclass[letterpaper, 10 pt, conference]{ieeeconf}
\IEEEoverridecommandlockouts
\usepackage{amsmath,amssymb,amsfonts}
\usepackage{graphicx}
\usepackage{booktabs}
\usepackage{multirow}
\usepackage{algorithm}
\usepackage{xcolor}
\usepackage{url}
\usepackage{cite}
\usepackage{microtype}
\usepackage{flushend}
\makeatletter\let\NAT@parse\undefined\makeatother
\usepackage[hidelinks]{hyperref}

\let\oldthebibliography\thebibliography
\renewcommand{\thebibliography}[1]{%
  \oldthebibliography{#1}%
  \footnotesize%
  \setlength{\itemsep}{0.5pt plus 0.2pt}%
  \setlength{\parskip}{0pt}%
}

\title{\LARGE \bf
Lagrange: Topology-Aware Compilation and Adaptive Contact-Pool Isolation\\
for Heterogeneous GPU Robot Learning
}

\author{Fangcheng Jin$^{1}$, Yuqi Wang$^{3}$, Xiaoze Yuan$^{3}$, Guodong Yang$^{1,2}$, Zhengtao Zhang$^{1}$, En Li$^{1,2}$,\\
Xinran Yu$^{2}$, Hongzheng Sun$^{1}$, Xiaolong Hui$^{3}$, Tianbo Yang$^{1}$, and Boqian Liu$^{4}$%
\thanks{Code and reproducible benchmarks are available at \url{https://github.com/PoirotJin/Lagrange}.}%
\thanks{$^{1}$Institute of Automation, Chinese Academy of Sciences, Beijing, China.}%
\thanks{$^{2}$School of Artificial Intelligence, University of Chinese Academy of Sciences, Beijing, China.}%
\thanks{$^{3}$Beijing Zhongke Huiling Robot Technology Co., Ltd., Beijing, China.}%
\thanks{$^{4}$Beijing Institute of Technology, Beijing, China.}}

\begin{document}
\maketitle
\thispagestyle{empty}
\pagestyle{empty}

\begin{abstract}
GPU-parallel physics engines accelerate robot reinforcement learning by stepping thousands of environments in lockstep inside a single compiled execution graph. However, this design assumes a static scene topology and a fixed shared contact pool across all parallel worlds. When training spans heterogeneous scenes, such as variable-object clutter, articulated furniture, uneven terrain, or multiple robot morphologies, practitioners must either pad every world to the union of all objects, wasting memory and compute, or step separate simulator instances serially, sacrificing GPU concurrency. We present Lagrange, a topology-aware compilation and runtime layer built atop MuJoCo Warp. Lagrange formulates heterogeneous batched simulation as a memory-constrained partitioning problem, pairing an offline analytical compiler that accounts for convex-collision scratchpad memory with a two-stage runtime controller that adapts contact capacity as policy behavior evolves. To preserve learning signals under bounded memory, we further analyze contact-correlated pool overflows and introduce fault-aware advantage estimation alongside live state-preserving pool expansion. On heterogeneous manipulation and humanoid locomotion benchmarks, Lagrange improves throughput by up to $1.7\times$ while reducing peak memory by $79\%$ relative to unified padding, accelerates end-to-end policy optimization by $1.8\times$ over serial multi-instance execution, and reaches target humanoid locomotion thresholds $1.4\times$ to $2.0\times$ faster in wall-clock time across multiple random seeds.
\end{abstract}

\section{Introduction}

\begin{figure*}[t]
    \centering
    \includegraphics[width=0.96\textwidth]{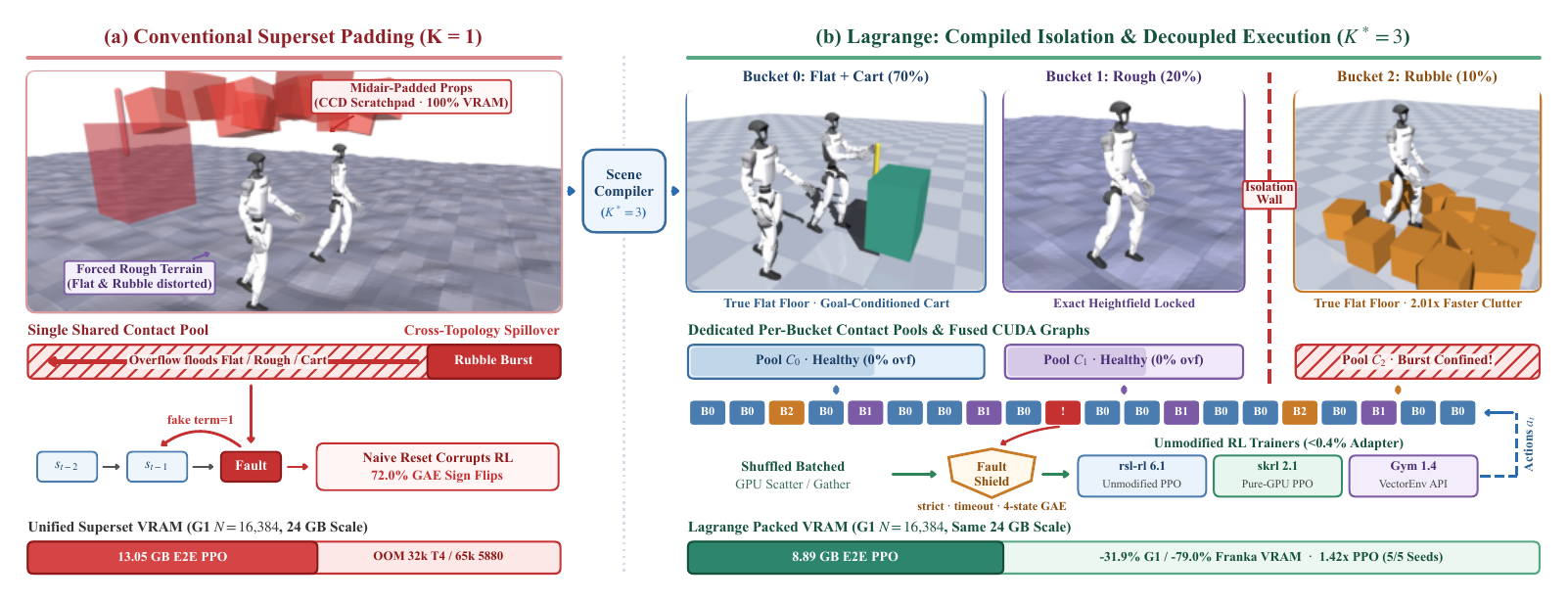}
    \caption{Overview of Lagrange on heterogeneous Unitree G1-29DoF scenes. (a) Unified superset padding parks unused props in midair (translucent red) and shares one contact pool. (b) Lagrange partitions topologies into isolated GPU buckets with calibrated contact budgets, native terrain geometry, asynchronous multi-stream scheduling, and fault-aware advantage estimation.}
    \label{fig:arch}
\end{figure*}

GPU-parallel physics simulation has transformed legged locomotion, humanoid control, and robotic manipulation by enabling reinforcement learning (RL) agents to collect tens of millions of contact-rich transitions in minutes~\cite{makoviychuk2021isaac,rudin2022learning,mittal2023orbit,mittal2025isaaclab,radosavovic2024humanoid,he2025asap}. Modern Structure-of-Arrays (SoA) engines such as MuJoCo Warp~\cite{mujoco_warp2025} achieve high throughput by capturing one static kinematic tree and one shared contact buffer into a single CUDA Graph executed across $N$ worlds in lockstep.

As robot learning moves toward generalist policies across variable-object tabletop piles, articulated carts, mixed terrains, and multi-embodiment suites, this static-topology assumption creates a structural bottleneck. Three failure modes arise in practice. First, unified superset padding allocates the union of all objects in every world and parks unused props in midair. Even without contact, batched dynamics and factorization scale with compiled degrees of freedom (DOFs), while including any convex prop activates convex-collision scratchpad memory inside captured CUDA Graphs, triggering early out-of-memory (OOM) cliffs. Second, stepping $K$ separate simulator instances serially in Python avoids padding waste, but serialized kernel launches underutilize the GPU and run slower than unified padding at common RL batch sizes. Third, under tight contact budgets, pool overflows are not uniform noise: they concentrate selectively in the highest-contact states. Treating overflowed steps as episode terminations reverses policy gradients on contact-rich states and collapses locomotion, while masking them alone censors high-contact experience unless contact capacity adapts.

Existing GPU simulation frameworks address different facets of this landscape. Isaac Gym~\cite{makoviychuk2021isaac} and Isaac Lab~\cite{mittal2023orbit,mittal2025isaaclab} established GPU-resident PhysX training for legged and humanoid robots~\cite{rudin2022learning,gu2024humanoidgym,liao2024berkeleyhumanoid}, with Isaac Lab~3.0 adding Warp-backed Newton factories and multi-asset spawning. In parallel, generalized-coordinate engines including Brax~\cite{freeman2021brax}, MJX and MuJoCo Playground~\cite{zakka2025mujocoplayground}, MuJoCo Warp~\cite{mujoco_warp2025}, mjlab~\cite{mjlab2025}, Genesis~\cite{genesis2024}, Newton~\cite{newton2025physics}, and Kamino~\cite{tsounis2026kamino} bring articulated MuJoCo dynamics~\cite{todorov2012mujoco} to GPU batching, while Madrona~\cite{shacklett2023madrona} and ManiSkill3~\cite{tao2025maniskill3} target data-oriented and PhysX-backed heterogeneous manipulation. Unlike PhysX-native heterogeneity in ManiSkill3, or single-model pools in mjlab and Newton's MuJoCo solver (which reject variable-object or mixed-morphology world additions), Lagrange operates above MuJoCo Warp as a topology compiler and multi-stream bucket runtime.

On the learning side, standard RL runners such as rsl-rl~\cite{rudin2022learning}, skrl~\cite{serrano2023skrl}, Sample Factory~\cite{petrenko2020samplefactory}, EnvPool~\cite{weng2022envpool}, and Gymnasium~\cite{towers2024gymnasium} decouple policy optimization~\cite{schulman2017ppo}, motion imitation~\cite{peng2021amp,luo2023phc,harvey2020lafan1}, and differentiable short-horizon control~\cite{xu2022shac} from physics internals. Prior work established that conflating time limits with true termination biases value bootstrapping~\cite{pardo2018time,schulman2016gae}; we extend this analysis to GPU contact-pool overflows and integrate standard domain randomization practices~\cite{tobin2017domain,peng2018simtoreal,hwangbo2019learning,lee2020learning,kumar2021rma} for downstream transfer verification.

Our key observation is that scene heterogeneity is largely known before training begins, whereas peak contact demand evolves with the policy. Combining offline memory-aware partitioning with runtime contact capacity control and fault-aware advantage estimation resolves both static memory waste and dynamic overflow bias (Fig.~\ref{fig:arch}). This paper makes four contributions:
\begin{enumerate}
    \item We formulate heterogeneous GPU-parallel simulation as a memory-constrained topology partitioning problem that explicitly models inactive-DOF compute, convex-collision scratchpad discontinuities, and per-bucket launch overhead.
    \item We develop an offline Pareto dynamic programming compiler and an asynchronous multi-stream bucket runtime that support compiled multi-topology scenes and manual-bucketed multi-embodiment training without modifying downstream RL libraries.
    \item We show that contact-pool overflow induces state-dependent gradient corruption and high-contact censoring, and combine fault-aware advantage estimation with two-stage runtime contact capacity expansion and memory preflight guards to address both effects.
    \item We evaluate Lagrange across heterogeneous manipulation, multi-seed humanoid locomotion, long-horizon endurance, and cross-embodiment benchmarks, and characterize the regimes where partitioning and dynamic budgeting succeed or incur trade-offs.
\end{enumerate}

\section{Problem Formulation}

Consider training a policy across $N$ parallel environments sharing a single robot embodiment with $v_0$ base DOFs over $K_{\mathrm{in}}$ distinct scene topologies $\mathcal{T}=\{1,\dots,K_{\mathrm{in}}\}$. Each topology $\tau \in \mathcal{T}$ specifies a terrain signature $g_\tau$, rigid-prop count $s_\tau$, articulated-prop signature $a_\tau$, world count $N_\tau$ ($\sum_\tau N_\tau = N$), and active DOF count $v_\tau^{\mathrm{act}} = v_0 + 6s_\tau + d(a_\tau)$. Multi-embodiment training with distinct robots $\{v_{0,b}\}$ is handled by our manual-bucketed runtime in Section~\ref{sec:runtime}.

A compilation plan partitions $\mathcal{T}$ into $K \in \{1,\dots,K_{\mathrm{in}}\}$ execution buckets $\mathcal{P}=\{b_1,\dots,b_K\}$. Each bucket owns an independent physics model and data allocation with compiled DOFs $v_b = \max_{\tau \in b} v_\tau^{\mathrm{act}}$, shared contact pool capacity $C_b$, per-world constraint cap $J_b$, and estimated GPU memory $\hat{M}(b)$. Each world $i \in b$ carries $v_b - v_i^{\mathrm{act}}$ padded DOFs parked in midair. Under a device memory budget $M_{\mathrm{budget}}$, we seek a partition and contact budget minimizing total step latency:
\begin{equation}
\begin{aligned}
    \min_{\mathcal{P},\,\{(C_b, J_b)\}} &\sum_{b \in \mathcal{P}} \Big(\hat{T}_{\mathrm{phys}}(b) + \hat{c}_{\mathrm{launch}}\Big) \\
    \text{s.t.} \quad &\sum_{b \in \mathcal{P}} \hat{M}(b) \le M_{\mathrm{budget}},
\end{aligned}
    \label{eq:opt}
\end{equation}
subject to physical-fidelity constraints that prevent merging distinct terrains or distinct non-empty articulated props.

In addition to memory feasibility, each bucket must satisfy contact capacity $C_b \ge \sup_t c_b(t)$ and $J_b \ge \sup_t j_b(t)$, where $c_b(t)$ and $j_b(t)$ denote active contacts and per-world constraints under the evolving policy. Because peak contact demand cannot be known exactly at compile time, capacity violations can still occur during training. When MuJoCo Warp signals a broadphase, narrowphase, constraint-buffer, or acceleration overflow (or a non-finite state), the transition enters a fourth outcome beyond running, terminated, and truncated, which we denote as a simulation fault. Because overflow concentrates in contact-rich states, capacity violations censor data selectively rather than adding uniform noise. Let $g_{\mathrm{ref}}$ be the oracle policy gradient without drops and $g_{\mathrm{masked}}$ the gradient under a drop mask $m \in \{0,1\}^{T \times N}$. Under i.i.d.\ uniform drops, fault-masked advantage estimation is unbiased in expectation; under contact-correlated drops, masking prevents backward temporal corruption but still censors high-contact transitions unless $(C_b, J_b)$ expands to drive overflow toward zero.

\section{Method}

\subsection{Memory-Aware Scene Compilation}

Parking unused props in midair eliminates their contact constraints, but batched dynamics, sparse Cholesky factorization, and workspace allocation still scale with compiled DOFs. We model effective per-world DOF load as
\begin{equation}
    v_{\mathrm{eff}}(i, b; \pi) \;=\; v_i^{\mathrm{act}} + \eta_\pi \big(v_b - v_i^{\mathrm{act}}\big), \quad \eta_\pi \in [0, 1],
    \label{eq:veff}
\end{equation}
where the padding factor $\hat{\eta}_\pi$ and per-bucket launch overhead $\hat{c}_{\mathrm{launch}}$ are calibrated once per GPU architecture via seven micro-probes (requiring $17.4\,\text{s}$ cold and $0\,\text{s}$ once cached). Estimated physics work in flat-world equivalents is $\hat{T}_{\mathrm{phys}}(b;\pi) = \tau(g_b)\sum_{i\in b}(v_{\mathrm{eff}}(i,b;\pi)/v_0)^\gamma$, with $\gamma{=}1.35$, $\tau(\text{flat}){=}1.0$, and $\tau(\text{rough}){=}1.45$.

Profiling MuJoCo Warp memory allocations alongside per-process NVML peaks exposes a sharp memory discontinuity: primitive-only buckets require roughly $0.12\,\text{MB}$ per world, whereas including any convex or articulated prop activates the convex-collision (CCD/EPA) scratchpad inside CUDA Graph capture at approximately $16.8\,\text{KB}$ per contact, over $30\times$ higher per-contact memory:
\begin{equation}
    \hat{M}(b) = M_{\mathrm{fix}} + \begin{cases}
        N_b(\alpha_0{+}\alpha_r \mathbb{I}_r){+}\alpha_{\mathrm{ccd}} C_b, & \text{convex}, \\
        N_b(\beta_0{+}\beta_r \mathbb{I}_r{+}\beta_j J_b){+}\beta_c C_b, & \text{primitive}.
    \end{cases}
    \label{eq:vram}
\end{equation}
Algorithm~\ref{alg:compiler} solves Pareto dynamic programming over terrain-compatible, DOF-contiguous partitions within $0.1$ to $0.5\,\text{s}$, guaranteeing optimality over this admissible partition space under the analytical model.

\begin{algorithm}[t]
\caption{Memory-Aware Pareto Dynamic Programming Compiler}
\label{alg:compiler}
\footnotesize
\resizebox{\linewidth}{!}{%
\begin{tabular}{@{}l@{}}
\textbf{Input:} Single-embodiment recipes $\{r_i\}_{i=1}^N$, $(\hat{\eta}_\pi, \hat{c}_{\mathrm{launch}})$, budget $M_{\mathrm{budget}}$ \\
\textbf{Output:} Minimum-cost feasible partition $\mathcal{P}^*=\{b_1,\dots,b_{K^*}\}$ and budgets $\{(C_b, J_b)\}$ \\
\midrule
Group recipes by $(s_\tau, a_\tau, g_\tau)$ into $K_{\mathrm{in}}$ pure groups; partition by terrain $g$. \\
\textbf{for each} terrain class $g$ (sorted by active DOF $v_\tau^{\mathrm{act}}$) \textbf{do} \\
\quad $\mathcal{F}_g[0] \leftarrow \{(0, 0, \varnothing)\}$;\quad \textbf{for} $i = 1 \dots m_g$ \textbf{do} \\
\quad\quad \textbf{for} $j = 0 \dots i{-}1$ with compatible articulated signature on $[j{+}1..i]$ \textbf{do} \\
\quad\quad\quad Form $b_{j,i}$; evaluate $\Delta c = \hat{T}_{\mathrm{phys}}(b_{j,i})+\hat{c}_{\mathrm{launch}}$, $\Delta m = \hat{M}(b_{j,i})$. \\
\quad\quad\quad Extend $(c{+}\Delta c, m{+}\Delta m)$ into $\mathcal{F}_g[i]$ if $m{+}\Delta m \le M_{\mathrm{budget}}$. \\
\quad\quad $\mathcal{F}_g[i] \leftarrow \mathrm{PrunePareto}(\mathcal{F}_g[i])$ \quad\emph{// retain non-dominated cost--memory pairs} \\
Merge $\{\mathcal{F}_g[m_g]\}_g$ via Pareto knapsack under $M_{\mathrm{budget}}$; \textbf{return} min-cost $\mathcal{P}^*$. \\
\end{tabular}}
\end{algorithm}

\subsection{Runtime Contact Capacity Control}
\label{sec:adaptive_budget}

Manually tuning per-bucket contact budgets $(C_b, J_b)$ is brittle: conservative allocations waste convex-collision memory, while tight allocations overflow once exploration discovers dense contacts or curricula add obstacles. Lagrange automates contact budgeting in two stages.

In Stage~1, an initial dynamic probe steps $256$ environments per bucket for $40$ steps under random actions ($\sigma{=}0.85$), recording the 99.9th percentile of active contacts and per-world constraints and initializing $(C_b, J_b)$ with a $1.30\times$ to $1.35\times$ safety margin aligned to hardware warp widths ($64$ and $32$).

In Stage~2, a monotonic high-water controller monitors cross-step GPU peak fill ratios and overflow counts once per rollout boundary, avoiding per-step host synchronization. Maintaining separate cross-step high-water registers ensures that transient mid-rollout contact spikes are captured even if demand subsides before the final control step. Whenever peak fill reaches $0.90$ or new overflows occur on bucket $b$, the controller proposes $1.5\times$ monotonic growth and runs a memory preflight check against both the user memory cap and live GPU free headroom via Eq.~\eqref{eq:vram}. Over-budget proposals are refused cleanly without crashing.

When growth is permitted, the runtime reallocates only bucket $b$'s simulation data, recaptures its CUDA Graph, and copies live joint positions, velocities, actuator states, applied forces, and solver warmstarts on GPU. Old Warp buffers are released via garbage collection without invoking PyTorch's global cache flush, which would otherwise free allocator blocks baked into sibling buckets' live CUDA Graphs. State migration preserves positions and velocities bitwise ($\max L_\infty = 0.0$), and 20-step rollouts remain within $1.0003\times$ of the engine's atomic contact-ordering noise floor. Because expansion occurs at rollout boundaries, it protects subsequent steps rather than retroactively replaying overflowed transitions.

\subsection{Fault-Aware Multi-Bucket Policy Learning}
\label{sec:runtime}

Each bucket executes a fused CUDA Graph covering control substeps, PD actuation, contact sensing, peak tracking, and kinematics. At every control step, the multi-bucket runtime launches all $K$ bucket graphs asynchronously on dedicated CUDA streams, performs a single batched flag synchronization for episode resets and overflows, and gathers unified observation and action tensors for the policy.

For mixed-morphology training, observation statistics differ sharply across robots because joint ranges and body masses vary. Pooling statistics across embodiments allows the largest group to dominate normalization. We therefore maintain independent running mean and variance statistics per bucket using finite-row Welford updates before feeding observations to the shared policy, ensuring that neither incompatible joint scales nor isolated non-finite rows corrupt healthy buckets.

Core simulation modules maintain zero dependency on external RL libraries. Thin adapters expose standard vectorized interfaces and enforce a three-mode fault contract: a strict mode halts on any fault; a compatibility mode converts simulation faults into zero-reward timeout bootstraps for unmodified third-party learners, shrinking local TD error shocks by roughly two orders of magnitude from $-V(s_t)$ to $-(1{-}\gamma)V(s_t)$; and a validity-aware mode applies branchless four-state Generalized Advantage Estimation (GAE). In four-state GAE, invalid or non-finite rows break backward recursion without NaN propagation and are excluded from policy losses and normalizer updates. Masking prevents training collapse, while Stage-2 capacity expansion removes the underlying overflow source.

\section{Experiments}

\subsection{Experimental Setup}
\label{sec:exp_setup}

All primary benchmarks run on a single NVIDIA RTX 5880 Ada GPU (48\,GB) using MuJoCo~4.1.0, MuJoCo Warp~4.1.0, Warp~1.17.0, PyTorch~2.8.0+cu128, and unmodified rsl-rl-lib~6.1.0, supplemented by cross-GPU scaling on Tesla T4 (16\,GB) and NVIDIA L4 (24\,GB) GPUs. Each experimental arm runs in an isolated subprocess with per-PID NVML peak memory monitoring and dynamic sinusoidal actions for throughput scaling. Learning metrics report interquartile mean (IQM) and 95\% bootstrap confidence intervals~\cite{agarwal2021deep}, verified on an independent pure-CPU MuJoCo~4.1.0 referee using displacement and velocity-tracking criteria that reject standing-still policies. Over 100 control steps (400 substeps), Lagrange matches pure-CPU MuJoCo to $3.1\times 10^{-5}\,\text{rad}$.

\subsection{Scaling, Memory Efficiency, and Compilation Trade-Offs}
\label{sec:exp_scaling}

\begin{figure*}[t]
    \centering
    \includegraphics[width=0.96\textwidth]{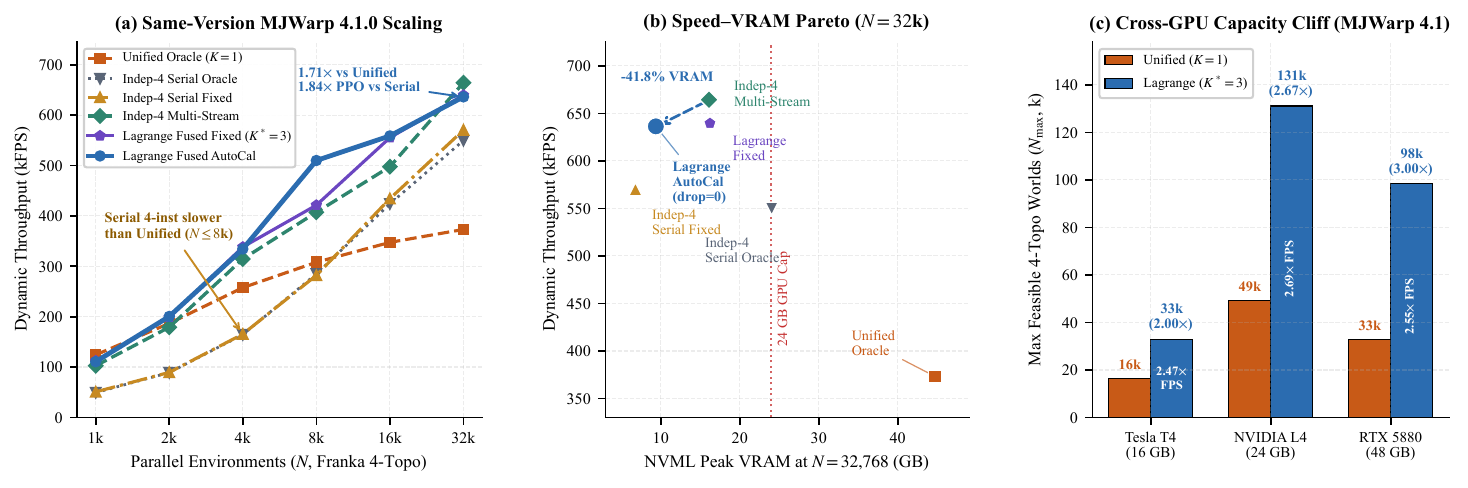}
    \caption{Same-version scaling ablation and cross-GPU capacity limits under dynamic actions. (a) Franka 4-topology throughput scaling across batch sizes. (b) Throughput--memory Pareto frontier at $N{=}32{,}768$. (c) Unitree G1 4-topology concurrency limits across three GPUs.}
    \label{fig:e1_gpu}
\end{figure*}

To test why naive multi-instance execution does not resolve heterogeneous batching, we construct a 4-topology Franka Panda 9-DoF tabletop manipulation suite (50\% single cube, 25\% articulated drawer with cube, 15\% 6-cube clutter, 10\% 16-cube pile) and run a six-arm factorial ablation inside the same MuJoCo Warp~4.1.0 engine (Table~\ref{tab:e1_franka}, Fig.~\ref{fig:e1_gpu}a--b). Stepping four separate instances serially eliminates midair padding, but serialized launches underutilize the GPU at small and moderate batch sizes and bottleneck end-to-end PPO. Launching buckets asynchronously across CUDA streams restores GPU utilization and nearly doubles PPO speed, yet maintaining separate workspaces with fixed hand-tuned pools substantially inflates peak memory. Coalescing compatible topologies ($K{=}4{\to}3$) and enabling two-stage adaptive budgeting resolves this trade-off: Lagrange achieves the highest end-to-end PPO throughput ($1.8\times$ over serial loops) while retaining near-peak scaling speed, cutting peak memory dramatically relative to both fixed multi-stream and unified padding at zero contact drop.

\begin{table}[t]
\centering
\caption{Same-Version MuJoCo Warp 4.1.0 Factorial Ablation on 4-Topology Franka Manipulation (Scaling and 3-Seed PPO, $N{=}4{,}096$).}
\label{tab:e1_franka}
\scriptsize
\setlength{\tabcolsep}{1.5pt}
\begin{tabular}{@{}lcccc@{}}
\toprule
\textbf{Method} & \textbf{$4\text{k}$ FPS / GB} & \textbf{$32\text{k}$ FPS / GB} & \textbf{PPO FPS} & \textbf{Drop} \\
\midrule
Unified Oracle ($K{=}1$) & 257.6k / 6.03 & 373.1k / 44.72 & 149.7k$^*$ & 0.0 / 0.43\%$^*$ \\
Indep-4 Serial Oracle & 164.3k / 3.47 & 549.6k / 24.04 & --- & 0.0 \\
Indep-4 Serial Fixed & 165.5k / \textbf{1.38} & 570.3k / \textbf{6.79} & 103.4k & 0.321\% \\
Indep-4 Multi-Stream & 314.6k / 2.57 & \textbf{664.3k} / 16.10 & 176.5k & 0.007\% \\
Lagrange Fused Fixed & \textbf{338.3k} / 2.53 & 639.6k / 16.22 & 189.2k & 0.003\% \\
\textbf{Lagrange Adaptive} & 334.4k / 1.69 & 636.3k / \textbf{9.37} & \textbf{189.7k} & \textbf{0.0} / 0.008\% \\
\bottomrule
\end{tabular}
\par\vspace{2pt}
\raggedright\scriptsize{$^*$5-seed paired matched-budget PPO IQM ($149.7\text{k}$ FPS, $0.427\%$ drop vs.\ Lagrange $187.2\text{k}$ [$1.25\times$], $0.006\%$ drop). Drop lists $32\text{k}$ scaling / PPO mean.}
\end{table}

We next evaluate automated compilation beyond hand-tuned four-topology suites on 12 unseen 10- and 12-topology Unitree G1 workloads spanning three memory caps and four topology distributions (Table~\ref{tab:compiler_heur}). Unified padding and padding-unaware greedy partitioning both violate tight caps on skewed-cart workloads, whereas splitting every topology sacrifices average throughput through launch overhead. Lagrange's compiler achieves full feasibility in under half a second while cutting memory substantially below both unified padding and fixed manual heuristics. Because Eq.~\eqref{eq:vram} conservatively omits cross-bucket Warp memory-pool reuse, it trades a small throughput margin on looser caps for strict feasibility. Controlled ablations on the same 12 workloads confirm that Pareto dynamic programming matches or improves upon a cost-aware greedy baseline sharing the same cost model at comparable measured throughput, whereas removing convex-collision scratchpad costing alters two-thirds of the partitions and under-predicts memory by $6.6\,\text{GB}$ on the largest skewed-cart tier. CCD-aware costing therefore guards against severe memory underestimation, while dynamic programming provides a fast, principled solver rather than a throughput advantage over cost-aware greedy search.

\begin{table}[t]
\centering
\caption{Compiler Evaluation on 12 Unseen 10/12-Topology G1 Workloads (12/16/24\,GB Caps, RTX 5880 Ada).}
\label{tab:compiler_heur}
\scriptsize
\setlength{\tabcolsep}{2.2pt}
\begin{tabular}{@{}lccccc@{}}
\toprule
\textbf{Method} & \textbf{Feas.} & \textbf{Regret (Max)} & \textbf{Speedup} & \textbf{VRAM} & \textbf{$K$} \\
\midrule
Unified ($K{=}1$) & 9/12$^*$ & 10.2\% (21.0\%) & 1.00$\times$ & 18.03\,G & 1 \\
All-Split & 12/12 & 20.7\% (30.0\%) & 0.99$\times^\dagger$ & \textbf{6.32\,G} & 10--12 \\
Greedy ($\eta{=}0$) & 9/12$^*$ & 9.2\% (20.6\%) & 1.09$\times$ & 15.12\,G & 2 \\
Manual $K{=}3$ / $K{=}4$ & 12/12 & \textbf{1.7\% / 2.9\%} & \textbf{1.23 / 1.21$\times$} & 12.04 / 10.86\,G & 3--4 \\
\textbf{Lagrange Compiler} & \textbf{12/12} & 4.7\%$^\ddagger$ (15.3\%) & 1.20$\times$ & \textbf{9.65\,G} & 2--5 \\
\bottomrule
\end{tabular}
\par\vspace{2pt}
\raggedright\scriptsize{$^*$Exceeds caps on all 3 skewed-cart tiers (up to $33.3\,\text{GB}$). $^\dagger$Slower than Unified on average. $^\ddagger$Fastest with $33$--$44\%$ lower memory than Manual $K{=}3/4$ on 24\,GB skewed-cart ($346.3\text{k}$, $11.6\,\text{GB}$) and rough-heavy ($178.3\text{k}$, $10.4\,\text{GB}$).}
\end{table}

Across three GPU tiers on 4-topology Unitree G1 (Fig.~\ref{fig:e1_gpu}c), unified padding hits early OOM cliffs as concurrency scales, whereas Lagrange unlocks $2.0\times$ to $3.0\times$ larger world counts and over $2.5\times$ higher peak throughput. For broader ecosystem context on the same RTX~5880 hardware, Table~\ref{tab:capabilities} compares architectural capabilities and 4-topology G1 probes across mjlab, Newton, Isaac Lab, and Genesis. To ensure a version-matched comparison with mjlab, we also benchmark Lagrange inside the identical MuJoCo Warp~3.10 environment, where it runs comfortably at $16\text{k}$ worlds (where unified mjlab hits OOM) and scales smoothly to $65\text{k}$ worlds, confirming that the scaling gap stems from topology partitioning and adaptive contact isolation rather than solver version differences. Because external engines still differ in solvers and asset pipelines, all primary causal claims rely on Table~\ref{tab:e1_franka}.

\begin{table}[t]
\centering
\caption{Architectural Capabilities and RTX~5880 (48\,GB) 4-Topology G1 Ecosystem Probes Across GPU Robot Runtimes.}
\label{tab:capabilities}
\scriptsize
\setlength{\tabcolsep}{1.8pt}
\resizebox{\linewidth}{!}{%
\begin{tabular}{@{}lccccc@{}}
\toprule
\textbf{Framework} & \textbf{Solver} & \textbf{Auto-Part.} & \textbf{Var.\ Obj.} & \textbf{Live Pool} & \textbf{5880 4-Topo Probe$^\ddagger$} \\
\midrule
\multirow{2}{*}{\textbf{Lagrange}} & MJW 4.1 & \multirow{2}{*}{\textbf{Pareto DP}} & \multirow{2}{*}{\textbf{Yes ($K^*$)}} & \multirow{2}{*}{\textbf{2-Stage}} & \textbf{451.8k @ 98k (0 OOM)} \\
 & MJW 3.10 & & & & \textbf{226.1k @ 65k (22.6\,G)} \\
mjlab 1.6.1 & MJW 3.10 & No & Midair$^*$ & Static & 81.2k @ 8k / \textbf{OOM @ 16k} \\
Newton 1.8 & SolverMJ & No & \textbf{No}$^\dagger$ & Static & \textbf{Err}$^\dagger$ ($7.5\times$ pad @ 16k) \\
Isaac Lab 2.3/3 & PhysX/MJW & No & PhysX & Static & 85.3k @ 16k / \textbf{ovf @ 32k} \\
Genesis 1.5.1 & Rigid & No & Static & Static & 100.6k @ 4k / \textbf{lim @ 8k} \\
\bottomrule
\end{tabular}}
\par\vspace{2pt}
\raggedright\scriptsize{$^*$Unified G1 hits OOM at $16\text{k}$ ($42.8\,\text{GB}$ at $8\text{k}$, vs.\ Lagrange $3.4\,\text{GB}$ at $8\text{k}$ and $6.2\,\text{GB}$ at $16\text{k}$ on identical MJW~3.10). $^\dagger$Heterogeneous world additions raise an immediate error. $^\ddagger$External engines span differing solvers and assets (Isaac Lab: 37-DoF PhysX USD, stack overflow at $32\text{k}$; Genesis: physics-only, Jacobian limit at $8\text{k}$).}
\end{table}

\subsection{Contact Overflow Bias and Runtime Capacity Control}
\label{sec:exp_fault}

\begin{figure*}[t]
    \centering
    \includegraphics[width=0.96\textwidth]{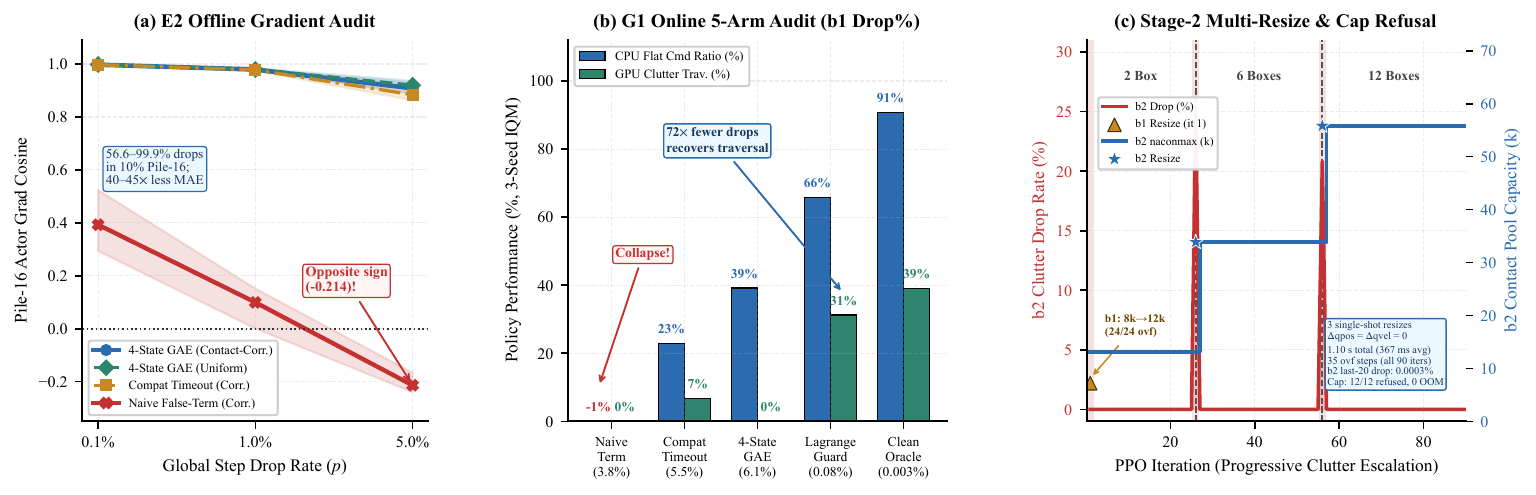}
    \caption{Contact-correlated fault audits and Stage-2 runtime capacity control. (a) Offline Franka PPO policy-gradient audit. (b) Online closed-loop G1 fault audit. (c) Runtime resizing and memory preflight rejection across a progressive clutter curriculum.}
    \label{fig:e2_fault}
\end{figure*}

To separate temporal advantage corruption from high-contact data censoring, we first audit full-batch PPO gradients offline against uncorrupted oracle rollouts ($N{=}4{,}096, T{=}24$, 3 seeds) from mid-training Franka policies (Table~\ref{tab:e2_audit}A, Fig.~\ref{fig:e2_fault}a). Under contact-correlated drops, naive termination propagates large upstream advantage errors and eventually reverses the actor gradient direction on the densest clutter bucket, whereas four-state GAE preserves strong gradient alignment across all drop rates. Even with exact masking, however, contact-correlated overflows concentrate overwhelmingly in the highest-contact bucket rather than uniformly across worlds, exposing selective censoring that masking alone cannot remove.

We confirm both mechanisms online in a closed-loop 5-arm Unitree G1 experiment with real fall terminations ($75\%$ flat, $25\%$ 12-box rubble, $N{=}4{,}096$, 180 iterations, 3 paired seeds) under a starved clutter constraint budget (Table~\ref{tab:e2_audit}B, Fig.~\ref{fig:e2_fault}b). Naive termination flips the sign of most upstream advantages preceding invalid steps and collapses locomotion across all seeds. Compatibility timeout bootstrapping and four-state GAE both prevent total collapse, yet persistent high-contact censoring still stalls clutter traversal under masking alone. Enabling Stage-2 runtime expansion grows the starved constraint cap on the first iteration, collapsing contact drops by nearly two orders of magnitude and recovering oracle-level traversal on the independent CPU referee.

\begin{table}[t]
\centering
\caption{Offline Gradient Audit (Franka, 3-Seed IQM) and Online 5-Arm Closed-Loop G1 Fault Audit ($N{=}4{,}096$, 3 Paired Seeds).}
\label{tab:e2_audit}
\scriptsize
\setlength{\tabcolsep}{1.6pt}
\begin{tabular}{@{}lccccc@{}}
\toprule
\multicolumn{6}{@{}l}{\emph{(A) Offline Gradient Audit (Contact-Correlated vs.\ Uniform Drops)}} \\
\textbf{Drop Rate / Handler} & \textbf{Act.\ $\cos$} & \textbf{Rel-$L_2$} & \textbf{P16 $\cos$} & \textbf{Up.\ MAE} & \textbf{P16\%} \\
\midrule
0.1\% Corr.\ / Naive Term. & 0.9655 & 0.240 & \textbf{0.3930} & \textbf{2.347} & \textbf{99.9\%} \\
0.1\% Corr.\ / \textbf{4-State GAE} & \textbf{0.9999} & \textbf{0.009} & \textbf{0.9974} & \textbf{0.052} & 99.9\% \\
1.0\% Corr.\ / Naive Term. & 0.7097 & 0.757 & \textbf{0.0994} & \textbf{2.345} & \textbf{68.3\%} \\
1.0\% Corr.\ / \textbf{4-State GAE} & \textbf{0.9995} & \textbf{0.031} & \textbf{0.9792} & \textbf{0.059} & 68.3\% \\
5.0\% Corr.\ / Naive Term. & 0.2823 & 1.436 & \textbf{$-$0.2138} & \textbf{2.370} & \textbf{56.6\%} \\
5.0\% Corr.\ / \textbf{4-State GAE} & \textbf{0.9961} & \textbf{0.088} & 0.9082 & 0.073 & 56.6\% \\
5.0\% Unif.\ / 4-State GAE & 0.9260 & 0.408 & 0.9197 & 0.241 & 10.0\% \\
\midrule
\multicolumn{6}{@{}l}{\emph{(B) Online Closed-Loop G1 PPO (Starved Clutter $J_{b1}{=}160$, 3 Seeds)}} \\
\textbf{Handler} & \textbf{$J_{b1}$} & \textbf{Drop} & \textbf{CPU Fl\%} & \textbf{GPU Cl\%} & \textbf{CPU $\Delta x$} \\
\midrule
Naive Term. & $160{\to}160$ & 3.75\% & $-$1.3\% & 0.0\% & 0.57\,m \\
Compat.\ Timeout & $160{\to}160$ & 5.48\% & 23.0\% & 6.8\% & 1.04\,m \\
4-State GAE & $160{\to}160$ & 6.13\% & 39.2\% & 0.0\% & 0.73\,m \\
\textbf{Lagrange Guard} & \textbf{160$\to$405} & \textbf{0.085\%} & \textbf{65.9\%} & \textbf{31.2\%} & \textbf{1.21\,m} \\
Clean Oracle & $512{\to}512$ & 0.003\% & 90.8\% & 39.1\% & 1.01\,m \\
\bottomrule
\end{tabular}
\end{table}

We further stress-test Stage-2 capacity control under a progressive G1 clutter curriculum ($2{\to}6{\to}12$ boxes over 90 iterations, $N{=}4{,}096$; Fig.~\ref{fig:e2_fault}c). Cross-step high-water tracking resolves all escalations in three single-shot live resizes ($1.10\,\text{s}$ total pause, versus five resizes under last-step monitoring) and eliminates post-transition overflow spikes on the next iteration. Each resize preserves live state bitwise ($\max L_\infty(q){=}\max L_\infty(\dot{q}){=}0.0$, including solver warmstarts); this zero deviation measures state migration itself and does not represent retroactive replay of the 35 trigger overflow steps across transitions, which affect at most $0.32\%$ of the $8.85\text{M}$ total transitions and are handled as zero-reward timeout bootstraps. Under tight memory caps, preflight refuses all $12/12$ over-budget expansions with zero observed OOMs while permitting safe growth when headroom exists. Additional boundary probes show that cross-step tracking cuts transient-burst stalls by $35\%$ relative to last-step monitoring and avoids repeated reallocation under non-monotonic demand, at the cost of retaining modest headroom ($+118\,\text{MB}$) during low-demand phases.

\subsection{Wall-Clock Policy Learning, Endurance, and Generalization}
\label{sec:exp_learning}

\begin{figure*}[t]
    \centering
    \includegraphics[width=0.96\textwidth]{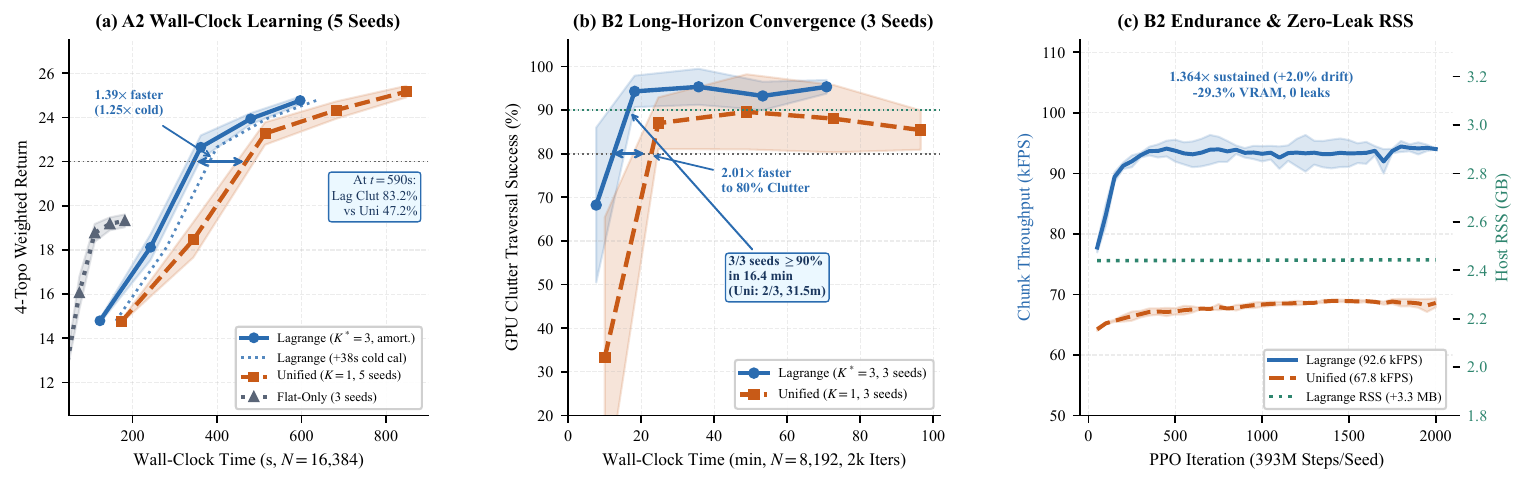}
    \caption{Wall-clock learning efficiency and endurance on 4-topology Unitree G1-29DoF using unmodified rsl-rl. (a) Five-seed wall-clock learning curves ($N{=}16{,}384$, $\pm 1\,\text{std}$). (b) Three-seed 2,000-iteration endurance traversal ($N{=}8{,}192$). (c) Sustained throughput and host memory over long-horizon runs.}
    \label{fig:g1_long}
\end{figure*}

On a unified 4-topology Unitree G1-29DoF locomotion suite (50\% flat, 20\% rough heightfield, 20\% articulated cart, 10\% 12-box rubble), we compare Lagrange ($K^*{=}3$) against unified padding using unmodified rsl-rl (Table~\ref{tab:g1_a2_b2}, Fig.~\ref{fig:g1_long}). Across five paired seeds ($N{=}16{,}384$, 200 iterations), Lagrange translates its simulation speedup and memory savings directly into faster wall-clock learning while cutting simulation faults by more than an order of magnitude. It reaches target return and cart-completion thresholds roughly $1.4\times$ faster amortized ($1.24\times$ to $1.28\times$ even when charging cold Stage-1 calibration) and holds a wide clutter-traversal lead at matched wall-clock time while matching final CPU-referee quality.

Over 2,000-iteration endurance runs ($N{=}8{,}192$, 3 paired seeds, $2.36\text{B}$ total steps), Lagrange sustains its throughput and memory advantages with essentially flat host RSS, indicating no runtime memory leakage. On the hardest rubble terrain, wall-clock gains compound over long horizons: Lagrange reaches $80\%$ clutter traversal $2.0\times$ faster, clears $90\%$ across all seeds, and achieves stronger rough-terrain tracking and cart displacement on the independent CPU referee.

\begin{table}[t]
\centering
\caption{Unitree G1 4-Topology 5-Seed Learning ($N{=}16\text{k}$, 200 Iters) and 3-Seed Endurance ($N{=}8\text{k}$, 2,000 Iters), IQM on RTX 5880 Ada.}
\label{tab:g1_a2_b2}
\scriptsize
\setlength{\tabcolsep}{1.3pt}
\begin{tabular}{@{}lccccc@{}}
\toprule
\textbf{Benchmark / Arm} & \textbf{E2E FPS} & \textbf{VRAM} & \textbf{Fault\%} & \textbf{Cart / Clut} & \textbf{CPU Fl$^\S$ / Cl} \\
\midrule
\multicolumn{6}{@{}l}{\emph{5-Seed Learning ($N{=}16{,}384$, 200 Iters; Flat-Only 3 Seeds)}} \\
Flat-Only ($K{=}1$) & 435.7k & 4.53\,G & 0.0002 & 0.0 / 0.5\% & 94.6 / 0.0\% \\
Unified ($K{=}1$) & 92.7k & 13.05\,G & 0.0226 & 100 / 95.8\% & 95.1 / 91.7\% \\
\textbf{Lagrange ($K^*{=}3$)} & \textbf{131.8k (1.42$\times$)} & \textbf{8.89\,G} & \textbf{0.0006} & \textbf{100} / 85.9\%$^*$ & 92.5 / \textbf{91.7\%}$^*$ \\
\midrule
\multicolumn{6}{@{}l}{\emph{3-Seed Endurance ($N{=}8{,}192$, 2,000 Iters, 393M Steps/Seed)}} \\
Unified ($K{=}1$) & 67.8k (+2.9\%) & 6.84\,G & 0.0155 & 99.5 / 85.4\% & 102.9$^\S$ / 100\% \\
\textbf{Lagrange ($K^*{=}3$)} & \textbf{92.6k (1.36$\times$)} & \textbf{4.84\,G} & \textbf{0.0004} & \textbf{100 / 95.3\%} & \textbf{96.4} / 91.7\%$^\dagger$ \\
\bottomrule
\end{tabular}
\par\vspace{2pt}
\raggedright\scriptsize{$^\S$CPU Fl reports velocity command ratio $\bar{v}_x / v_{\mathrm{cmd}}$ ($>100\%$ indicates slight overshoot). $^*$Fixed $n{=}8$ CPU referee across 5 seeds ($4/5$ reach $87.5$--$100\%$ clutter; at $t{=}590\,\text{s}$, Lagrange GPU clutter leads $83.2\%$ vs.\ $47.2\%$). $^\dagger$CPU rough tracking: $76.0\%$ vs.\ $46.3\%$; cart displacement: $4.65$ vs.\ $3.98\,\text{m}$; RSS $+3.3\,\text{MB}$.}
\end{table}

Finally, we assess cross-embodiment generalization alongside ecosystem interoperability and transfer. Using manual embodiment buckets with per-bucket normalization ($N{=}8{,}192$, 3 seeds), Lagrange trains one shared generalist policy across Unitree Go1 rough terrain, G1-21DoF flat, and G1-29DoF flat/cart simultaneously at $255.7\text{k}$ FPS, achieving strong performance across all three morphologies; on 4-topology Go1 scaling with frozen G1 calibration, it also yields $3.3\times$ to $4.0\times$ higher throughput than unified padding. For framework interoperability without modifying external learners, Lagrange supports model-based SuperMimic~\cite{liao2026supermimic} (37-clip LAFAN1 tracking across 3 seeds), skrl with negligible adapter overhead, and Gymnasium ($8/8$ environment conformance checks). For sim-to-sim transfer, a domain-randomized G1 4-topology policy exported to standalone NumPy and TorchScript ($1.2\times 10^{-6}$ max parity error) achieves $100\%$ survival with zero safety-shield e-stops across six pure-CPU MuJoCo perturbations, including zero-command standing, motor strength shifts, and $40\,\text{ms}$ action delay.

\section{Limitations and Conclusion}

Three limitations bound our current results. First, automated compilation targets single-embodiment heterogeneity; cross-morphology training relies on manual bucketing and exhibits higher heading variance on G1-29. Second, our analytical memory bound omits cross-bucket Warp memory-pool reuse, trading $2$--$3\%$ throughput on loose caps for conservative feasibility, and monotonic capacity expansion retains memory after non-monotonic demand drops. Third, all primary experiments evaluate single-GPU training and pure-CPU sim-to-sim transfer; multi-GPU scaling and physical robot experiments remain future work.

We presented Lagrange, a topology-aware compiler and adaptive contact-isolation runtime for heterogeneous GPU robot learning atop MuJoCo Warp. By combining CCD-aware Pareto partitioning, two-stage runtime contact capacity control with memory preflight, asynchronous multi-stream CUDA Graphs, and fault-aware advantage estimation, Lagrange removes the memory and overflow bottlenecks of unified padding while outperforming serial multi-instance execution in both throughput and wall-clock learning efficiency.

\bibliographystyle{IEEEtran}
\bibliography{references}

\begin{thebibliography}{10}
\providecommand{\url}[1]{#1}
\csname url@samestyle\endcsname
\providecommand{\newblock}{\relax}
\providecommand{\bibinfo}[2]{#2}
\providecommand{\BIBentrySTDinterwordspacing}{\spaceskip=0pt\relax}
\providecommand{\BIBentryALTinterwordstretchfactor}{4}
\providecommand{\BIBentryALTinterwordspacing}{\spaceskip=\fontdimen2\font plus
\BIBentryALTinterwordstretchfactor\fontdimen3\font minus
  \fontdimen4\font\relax}
\providecommand{\BIBforeignlanguage}[2]{{%
\expandafter\ifx\csname l@#1\endcsname\relax
\typeout{** WARNING: IEEEtran.bst: No hyphenation pattern has been}%
\typeout{** loaded for the language `#1'. Using the pattern for}%
\typeout{** the default language instead.}%
\else
\language=\csname l@#1\endcsname
\fi
#2}}
\providecommand{\BIBdecl}{\relax}
\BIBdecl

\bibitem{makoviychuk2021isaac}
V.~Makoviychuk, L.~Wawrzyniak, Y.~Guo, M.~Lu, K.~Storey, M.~Macklin,
  D.~Hoeller, N.~Rudin, A.~Allshire, A.~Handa, and G.~State, ``Isaac {Gym}:
  High performance {GPU}-based physics simulation for robot learning,'' in
  \emph{Advances in Neural Information Processing Systems (NeurIPS) Datasets
  and Benchmarks Track}, 2021.

\bibitem{rudin2022learning}
N.~Rudin, D.~Hoeller, P.~Reist, and M.~Hutter, ``Learning to walk in minutes
  using massively parallel deep reinforcement learning,'' in \emph{Conference
  on Robot Learning (CoRL)}, 2022, pp. 91--100.

\bibitem{mittal2023orbit}
M.~Mittal, C.~Yu, Q.~Yu, J.~Liu, N.~Rudin, D.~Hoeller, J.~L. Yuan, R.~Singh,
  Y.~Guo, H.~Mazhar, A.~Mandlekar, B.~Babich, G.~State, M.~Hutter, and A.~Garg,
  ``Orbit: A unified simulation framework for interactive robot learning
  environments,'' \emph{IEEE Robotics and Automation Letters (RA-L)}, vol.~8,
  no.~6, pp. 3740--3747, 2023.

\bibitem{mittal2025isaaclab}
M.~Mittal, P.~Roth, J.~Tigue, A.~Richard, O.~Zhang, P.~Du,
  A.~Serrano-Mu{\~n}oz, X.~Yao, R.~Zurbr{\"u}gg, N.~Rudin, L.~Wawrzyniak,
  M.~Rakhsha, A.~Denzler, E.~Heiden \emph{et~al.}, ``Isaac {Lab}: A
  {GPU}-accelerated simulation framework for multi-modal robot learning,''
  \emph{arXiv preprint arXiv:2511.04831}, 2025.

\bibitem{radosavovic2024humanoid}
I.~Radosavovic, T.~Xiao, B.~Zhang, T.~Darrell, J.~Malik, and K.~Sreenath,
  ``Real-world humanoid locomotion with reinforcement learning,'' \emph{Science
  Robotics}, vol.~9, no.~89, 2024.

\bibitem{he2025asap}
T.~He, J.~Gao, W.~Xiao, Y.~Zhang, Z.~Wang, J.~Wang, Z.~Luo, G.~He,
  N.~Sobanbabu, C.~Pan, Z.~Yi, G.~Qu, K.~Kitani, J.~K. Hodgins, L.~Fan, Y.~Zhu,
  C.~Liu, and G.~Shi, ``{ASAP}: Aligning simulation and real-world physics for
  learning agile humanoid whole-body skills,'' in \emph{Robotics: Science and
  Systems (RSS)}, 2025.

\bibitem{mujoco_warp2025}
{Google DeepMind} and {NVIDIA}, ``{MuJoCo Warp}: {GPU}-accelerated {MuJoCo}
  physics on {NVIDIA Warp},''
  \url{https://github.com/google-deepmind/mujoco_warp}, 2025.

\bibitem{gu2024humanoidgym}
X.~Gu, Y.-J. Wang, and J.~Chen, ``Humanoid-gym: Reinforcement learning for
  humanoid robot with zero-shot sim2real transfer,'' \emph{arXiv preprint
  arXiv:2404.05695}, 2024.

\bibitem{liao2024berkeleyhumanoid}
Q.~Liao, B.~Zhang, X.~Huang, X.~Huang, Z.~Li, and K.~Sreenath, ``Berkeley
  humanoid: A research platform for learning-based control,'' \emph{arXiv
  preprint arXiv:2407.21781}, 2024.

\bibitem{freeman2021brax}
C.~D. Freeman, E.~Frey, A.~Raichuk, S.~Girgin, I.~Mordatch, and O.~Bachem,
  ``Brax: A differentiable physics engine for large scale rigid body
  simulation,'' in \emph{Advances in Neural Information Processing Systems
  (NeurIPS) Datasets and Benchmarks Track}, 2021.

\bibitem{zakka2025mujocoplayground}
K.~Zakka, B.~Tabanpour, Q.~Liao, M.~Haiderbhai, S.~Holt, J.~Y. Luo,
  A.~Allshire, E.~Frey, K.~Sreenath, L.~A. Kahrs, C.~Sferrazza, Y.~Tassa, and
  P.~Abbeel, ``{MuJoCo} playground: An open-source framework for
  {GPU}-accelerated robot learning and sim-to-real transfer,'' in
  \emph{Robotics: Science and Systems (RSS)}, 2025.

\bibitem{mjlab2025}
{MuJoCo Lab Contributors}, ``mjlab: {Isaac Lab} {API} powered by {MuJoCo
  Warp},'' \url{https://github.com/mujocolab/mjlab}, 2025.

\bibitem{genesis2024}
{Genesis Authors}, ``Genesis: A generative and universal physics engine for
  robotics and beyond,'' \url{https://github.com/Genesis-Embodied-AI/Genesis},
  2024.

\bibitem{newton2025physics}
{NVIDIA}, {Google DeepMind}, and {Disney Research}, ``Newton: An open-source,
  {GPU}-accelerated physics engine for robotics simulation,''
  \url{https://github.com/newton-physics/newton}, 2025.

\bibitem{tsounis2026kamino}
V.~Tsounis, G.~Maloisel, C.~Schumacher, R.~Grandia, A.~Serifi, D.~M{\"u}ller,
  C.~Amevor, T.~Widmer, and M.~B{\"a}cher, ``Kamino: {GPU}-based simulation of
  rigid multi-body physics with kinematic loops,'' \emph{arXiv preprint
  arXiv:2603.16536}, 2026.

\bibitem{todorov2012mujoco}
E.~Todorov, T.~Erez, and Y.~Tassa, ``{MuJoCo}: A physics engine for model-based
  control,'' in \emph{IEEE/RSJ International Conference on Intelligent Robots
  and Systems (IROS)}, 2012, pp. 5026--5033.

\bibitem{shacklett2023madrona}
B.~Shacklett, L.~G. Rosenzweig, Z.~Xie, B.~Sarkar, A.~Szot, E.~Wijmans,
  V.~Koltun, D.~Batra, and K.~Fatahalian, ``An extensible, data-oriented
  architecture for high-performance, many-world simulation,'' \emph{ACM
  Transactions on Graphics (TOG)}, vol.~42, no.~4, pp. 1--13, 2023.

\bibitem{tao2025maniskill3}
S.~Tao, F.~Xiang, A.~Shukla, Y.~Qin, X.~Hinrichsen, X.~Yuan, C.~Bao, X.~Lin,
  Y.~Liu, T.-k. Chan, Y.~Gao, X.~Li, T.~Mu, N.~Xiao, A.~Gurha, V.~N. Rajesh,
  Y.~W. Choi, Y.-R. Chen, Z.~Huang, R.~Calandra, R.~Chen, S.~Luo, and H.~Su,
  ``{ManiSkill3}: {GPU} parallelized robotics simulation and rendering for
  generalizable embodied {AI},'' in \emph{Robotics: Science and Systems (RSS)},
  2025.

\bibitem{serrano2023skrl}
A.~Serrano-Mu{\~n}oz, D.~Chrysostomou, S.~B{\o}gh, and N.~Arana-Arexolaleiba,
  ``skrl: Modular and flexible library for reinforcement learning,''
  \emph{Journal of Machine Learning Research (JMLR)}, vol.~24, no. 254, pp.
  1--9, 2023.

\bibitem{petrenko2020samplefactory}
A.~Petrenko, Z.~Huang, T.~Kumar, G.~Sukhatme, and V.~Koltun, ``Sample factory:
  Egocentric {3D} control from pixels at 100000 {FPS} with asynchronous
  reinforcement learning,'' in \emph{International Conference on Machine
  Learning (ICML)}, 2020, pp. 7652--7662.

\bibitem{weng2022envpool}
J.~Weng, M.~Lin, S.~Huang, B.~Liu, D.~Makoviichuk, V.~Makoviychuk, Z.~Liu,
  Y.~Song, T.~Luo, Y.~Jiang, Z.~Xu, and S.~Yan, ``{EnvPool}: A highly parallel
  reinforcement learning environment execution engine,'' in \emph{Advances in
  Neural Information Processing Systems (NeurIPS)}, vol.~35, 2022, pp.
  22\,409--22\,421.

\bibitem{towers2024gymnasium}
M.~Towers, A.~Kwiatkowski, J.~Terry, J.~U. Balis, G.~De~Cola, T.~Deleu,
  M.~Goul{\~a}o, A.~Kallinteris, M.~Krimmel, A.~KG, R.~Perez-Vicente,
  A.~Pierr{\'e}, S.~Schulhoff, J.~J. Tai, H.~Shen, and O.~G. Younis,
  ``Gymnasium: A standard interface for reinforcement learning environments,''
  \emph{arXiv preprint arXiv:2407.17032}, 2024.

\bibitem{schulman2017ppo}
J.~Schulman, F.~Wolski, P.~Dhariwal, A.~Radford, and O.~Klimov, ``Proximal
  policy optimization algorithms,'' \emph{arXiv preprint arXiv:1707.06347},
  2017.

\bibitem{peng2021amp}
X.~B. Peng, Z.~Ma, P.~Abbeel, S.~Levine, and A.~Kanazawa, ``{AMP}: Adversarial
  motion priors for stylized physics-based character control,'' \emph{ACM
  Transactions on Graphics (TOG)}, vol.~40, no.~4, pp. 144:1--144:20, 2021.

\bibitem{luo2023phc}
Z.~Luo, J.~Cao, A.~W. Winkler, K.~Kitani, and W.~Xu, ``Perpetual humanoid
  control for real-time simulated avatars,'' in \emph{IEEE/CVF International
  Conference on Computer Vision (ICCV)}, 2023, pp. 10\,895--10\,904.

\bibitem{harvey2020lafan1}
F.~G. Harvey, M.~Yurick, D.~Nowrouzezahrai, and C.~Pal, ``Robust motion
  in-betweening,'' \emph{ACM Transactions on Graphics (TOG)}, vol.~39, no.~4,
  pp. 60:1--60:12, 2020.

\bibitem{xu2022shac}
J.~Xu, V.~Makoviychuk, Y.~Narang, F.~Ramos, W.~Matusik, A.~Garg, and
  M.~Macklin, ``Accelerated policy learning with parallel differentiable
  simulation,'' in \emph{International Conference on Learning Representations
  (ICLR)}, 2022.

\bibitem{pardo2018time}
F.~Pardo, A.~Tavakoli, V.~Levdik, and P.~Kormushev, ``Time limits in
  reinforcement learning,'' in \emph{International Conference on Machine
  Learning (ICML)}, 2018, pp. 4045--4054.

\bibitem{schulman2016gae}
J.~Schulman, P.~Moritz, S.~Levine, M.~Jordan, and P.~Abbeel, ``High-dimensional
  continuous control using generalized advantage estimation,'' in
  \emph{International Conference on Learning Representations (ICLR)}, 2016.

\bibitem{tobin2017domain}
J.~Tobin, R.~Fong, A.~Ray, J.~Schneider, W.~Zaremba, and P.~Abbeel, ``Domain
  randomization for transferring deep neural networks from simulation to the
  real world,'' in \emph{IEEE/RSJ International Conference on Intelligent
  Robots and Systems (IROS)}, 2017, pp. 23--30.

\bibitem{peng2018simtoreal}
X.~B. Peng, M.~Andrychowicz, W.~Zaremba, and P.~Abbeel, ``Sim-to-real transfer
  of robotic control with dynamics randomization,'' in \emph{IEEE International
  Conference on Robotics and Automation (ICRA)}, 2018, pp. 3803--3810.

\bibitem{hwangbo2019learning}
J.~Hwangbo, J.~Lee, A.~Dosovitskiy, D.~Bellicoso, V.~Tsounis, V.~Koltun, and
  M.~Hutter, ``Learning agile and dynamic motor skills for legged robots,''
  \emph{Science Robotics}, vol.~4, no.~26, p. eaau5872, 2019.

\bibitem{lee2020learning}
J.~Lee, J.~Hwangbo, L.~Wellhausen, V.~Koltun, and M.~Hutter, ``Learning
  quadrupedal locomotion over challenging terrain,'' \emph{Science Robotics},
  vol.~5, no.~47, p. eabc5986, 2020.

\bibitem{kumar2021rma}
A.~Kumar, Z.~Fu, D.~Pathak, and J.~Malik, ``{RMA}: Rapid motor adaptation for
  legged robots,'' in \emph{Robotics: Science and Systems (RSS)}, 2021.

\bibitem{agarwal2021deep}
R.~Agarwal, M.~Schwarzer, P.~S. Castro, A.~C. Courville, and M.~Bellemare,
  ``Deep reinforcement learning at the edge of the statistical precipice,'' in
  \emph{Advances in Neural Information Processing Systems (NeurIPS)}, vol.~34,
  2021, pp. 29\,304--29\,320.

\bibitem{liao2026supermimic}
Q.~Liao, Y.~Shao, J.~Long, K.~Zakka, R.~Horowitz, P.~Abbeel, and K.~Sreenath,
  ``{SuperMimic}: Scaling humanoid whole-body control with one differentiable
  world model,'' in \emph{Conference on Robot Learning (CoRL)}, 2026.

\end{thebibliography}

\end{document}